\documentclass[letterpaper]{article} % DO NOT CHANGE THIS
\usepackage{aaai2027}  % DO NOT CHANGE THIS
\usepackage[hyphens]{url}  % DO NOT CHANGE THIS
\usepackage{graphicx} % DO NOT CHANGE THIS
\usepackage{natbib}  % DO NOT CHANGE THIS AND DO NOT ADD ANY OPTIONS TO IT
\usepackage{caption} % DO NOT CHANGE THIS AND DO NOT ADD ANY OPTIONS TO IT
\usepackage{algorithm}
\usepackage{algorithmic}
\usepackage{tabularx}
\newcolumntype{Y}{>{\centering\arraybackslash}X}

\usepackage{newfloat}
\usepackage{listings}
\DeclareCaptionStyle{ruled}{labelfont=normalfont,labelsep=colon,strut=off} % DO NOT CHANGE THIS
\floatstyle{ruled}
\newfloat{listing}{tb}{lst}{}
\floatname{listing}{Listing}

\usepackage{booktabs}

\usepackage{amsmath}
\usepackage{amsfonts}
\usepackage{amssymb}
\usepackage{array}
\usepackage{multirow}
\usepackage[table]{xcolor}
\usepackage{subcaption}

\title{TeDiff: Test-Time Diffusion for Open-Set 2D-3D Cross-Modal Retrieval}
\author{
    Xianhe Li\textsuperscript{\rm 1,2,3},
    Jie Yu\textsuperscript{\rm 1,2,3},
    Wenjie Wang\textsuperscript{\rm 1,2,3},
    Xinwei He\textsuperscript{\rm 1,2,3}\corresponding,
    Yulong Wang\textsuperscript{\rm 1,2,3}\corresponding
}
\affiliations{
    
    \textsuperscript{\rm 1}Engineering Research Center of Intelligent Technology for Agriculture, Ministry of Education, China\\
    \textsuperscript{\rm 2}College of Informatics, Huazhong Agricultural University, China\\
    \textsuperscript{\rm 3}Key Laboratory of Smart Farming Technology for Agricultural Animals, Ministry of Agriculture and Rural Affairs, China
  \{lixh\_0318, wwj317\}@webmail.hzau.edu.cn, \{jieyu.gm, wangyulong6251\}@gmail.com, xwhe@mail.hzau.edu.cn
}

\begin{document}
\nocopyright
\maketitle

\begin{abstract}
Conventional 2D-3D cross-modal retrieval is under the closed-set setting, aiming to learn discriminative cross-modal representations for known, predefined categories. The learned correspondences, however, often generalize poorly to unseen categories in open-world scenarios. In this paper, we first introduce a novel open-set 2D-3D cross-modal retrieval task. Then, we propose a simple but effective framework termed Test-Time Diffusion (TeDiff) for this task. We demonstrate that by utilizing local neighborhood structures within the unseen gallery at test time, TeDiff effectively mitigates the semantic shift from seen to unseen categories. It works by constructing a similarity-aware neighborhood graph over unseen gallery features and performing feature diffusion, thereby strengthening informative local relations while reducing the influence of unreliable connections. With the diffused gallery, we further refine each query representation by aggregating the diffused features of its most relevant cross-modal neighbors, thereby improving the consistency between query and gallery. To bridge the modality gap, we further fuse point cloud geometric representations with visual features extracted from projected depth views for better alignment with 2D representations. Finally, we curate three benchmarks (\emph{i.e.}, OS-MN10-CMR, OS-MN40-CMR, and OS-ABO21-CMR) and conduct extensive evaluations. By re-implementing 12 competitive cross-modal methods as baselines, we show that TeDiff greatly surpasses all counterparts. Remarkably, we achieve substantial mAP gains of 24.36\% and 25.54\% over the best-performing counterpart on OS-MN10-CMR and OS-MN40-CMR, respectively.
\end{abstract}

% Uncomment the following to link to your code, datasets, an extended version or similar.
% You must keep this block between (not within) the abstract and the main body of the paper.

\begin{links}
    \link{Code}{https://github.com/Lixh-0318/TeDiff}

\end{links}
\iffalse
    \link{Datasets}{https://aaai.org/example/datasets}
    \link{Extended version}{https://aaai.org/example/extended-version}
\fi

\section{Introduction}
With the rapid advancement of 3D data acquisition~\cite{wang2024dust3r,keetha2024splatam} and content generation~\cite{tang2024lgm}, 2D-3D cross-modal retrieval has become an important task in multimodal learning, supporting broad applications such as autonomous navigation~~\cite{li2025uniscene, zhao2025drivedreamer4d}, embodied robotics~\cite{wang2024embodiedscan}, and augmented reality~\cite{xiu2025detecting}. Building on cross-modal representation learning~\cite{oord2018representation,radford2021learning,xu2022early}, current methods~\cite{afham2022crosspoint,feng2023rono,gan2024dac} have focused on aligning heterogeneous modalities within a shared embedding space. By assuming a closed-set setting, where training and testing are confined to predefined, fixed category sets, these approaches have demonstrated great progress~\cite{zhang2025dream,Yang2025Noise-Robust}.

\begin{figure}[t]
    \centering
    \includegraphics[width=\linewidth]{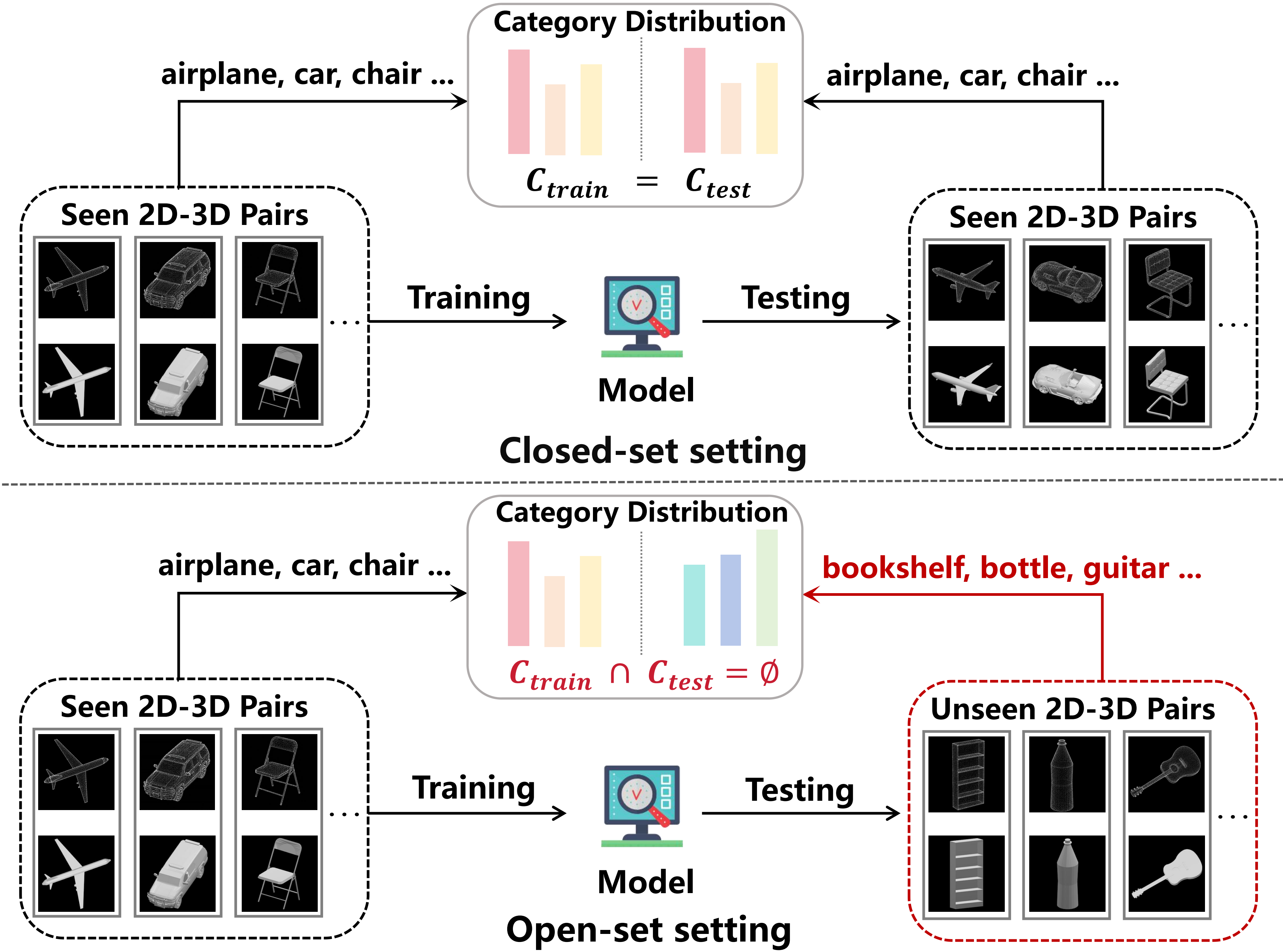}
 \caption{
Comparison between closed-set and open-set 2D-3D cross-modal retrieval. In the closed-set setting, the training and test category sets are identical ($C_{\text{train}}=C_{\text{test}}$), allowing models to learn effective cross-modal correspondences. In contrast, the open-set setting assumes disjoint training and test sets ($C_{\text{train}}\cap C_{\text{test}}=\varnothing$), introducing a semantic shift between seen and unseen
categories.
}
    \label{fig1}
\end{figure}
In practice, this closed-set assumption often breaks down. 
Real-world environments are inherently open, with object categories continuously evolving and expanding over time~\cite{wu2024towards,zhang2025few,zhang2025open}. 
Under such circumstances, existing methods struggle to produce generalized 2D–3D embeddings for unseen categories, leading to substantial performance degradation. For instance, the best-performing approach achieves only approximately 36\% mAP on our curated OS‑MN40‑CMR benchmark.
Addressing this challenging open-world scenario has therefore become an urgent need for modern 2D-3D search engines.

In this paper, we introduce open-set 2D–3D retrieval to learn generalized descriptors for unseen categories.
As illustrated in Figure~\ref{fig1}, unlike the conventional closed-set setting, our new task requires retrieving 2D and 3D objects from categories unseen during training. In this setting, the correspondences learned from seen categories must generalize to unseen categories, making cross-modal retrieval substantially more challenging~\cite{nguyen2024open3dis,zhou2024uni3d}.
Specifically, this task poses two key challenges.
First, the inherent \textbf{modality gap }between images and point clouds hinders effective 2D-3D representation alignment and limits cross-modal discriminability~\cite{zhang2022pointclip,xu2022image2point}.
Second, \textbf{semantic shifts} between seen and unseen categories make the
cross-modal correspondences learned on seen categories generalize poorly to unseen categories~\cite{he2025clip,wang2025describe}. 
Since unseen categories are unavailable during training, a natural question arises: \textit{Can we design a unified framework that bridges the modality gap while mitigating the effects of semantic shifts at test time?}

To this end, we propose Test-Time Diffusion (TeDiff), a novel framework for open-set 2D-3D cross-modal retrieval comprising three
key modules: Geometry-Visual Representation Fusion (GVRF), Gallery Neighborhood Diffusion (GND), and Cross-Modal Query Refinement (CMQR). Specifically, GVRF fuses point cloud geometric representations with visual features extracted from depth views, yielding more discriminative 3D representations and narrowing the modality gap between 2D and 3D representations. Motivated by the observation that local neighborhood structures in the gallery of unseen categories remain informative at test time, GND then constructs a similarity-aware neighborhood graph over the gallery features and diffuses features over weighted local relations. This process strengthens informative connections while downweighting unreliable ones, thereby improving the structural consistency of gallery representations under seen-to-unseen semantic shifts. Based on the diffused gallery structure, CMQR further refines each query representation by aggregating features from its most relevant cross-modal neighbors, improving the consistency between query and gallery representations for unseen-category retrieval. Extensive experiments on our newly constructed open-set benchmarks demonstrate the effectiveness of TeDiff. 
Our main contributions are summarized as follows:
%Extensive experiments on our newly constructed open-set benchmarks demonstrate the effectiveness of TeDiff.
\begin{itemize}
\item To our best knowledge, we are the first to study open-set 2D-3D cross-modal retrieval beyond the conventional closed-set assumption and further propose a simple but effective framework termed Test-Time Diffusion (TeDiff) for this task. 
\item To bridge modality gap, we propose to fuse point cloud geometric features with visual features extracted from projected depth views, yielding more discriminative 3D representations with improved cross-modal alignment.
\item To mitigate semantic shifts, we propose to enhance gallery representations by diffusing features over a similarity-aware neighborhood graph, while refining query representations by aggregating features from their most relevant cross-modal neighbors in the diffused gallery.
\item We curate three open-set 2D-3D cross-modal retrieval benchmarks and demonstrate that, on these benchmarks, TeDiff consistently outperforms state-of-the-art methods.
\end{itemize}

\section{Related Work} 
\subsection{Cross-Modal Retrieval}
\noindent
Cross-modal retrieval aims to learn a shared embedding space where semantically corresponding instances from heterogeneous modalities can be directly compared~\cite{hu2021learning}. Early approaches mainly relied on cross-modal metric learning to establish semantic correspondences between heterogeneous modalities~\cite{xing2002distance,schroff2015facenet}. Recent studies have extended this paradigm to 2D-3D retrieval by learning shared representations between images and 3D objects. Representative methods have continuously improved retrieval performance through multi-view representation learning~\cite{su2015multi,zhou2025cross}, point cloud representation learning~\cite{qi2017pointnet++,wang2025unipre3d}, and contrastive alignment with large-scale pre-training~\cite{liu2023openshape,xue2024ulip}.Despite these 
advances, most existing 2D–3D retrieval methods are developed under the closed-set assumption~\cite{jing2021cross,zhang2024fine,gan2024dac}, primarily focusing on learning cross-modal representations for seen categories. In contrast to previous work, we investigate the more practical open-set 2D–3D cross-modal retrieval setting, where the model must generalize to unseen categories without requiring any category-specific supervision.

\subsection{Open-Set Learning and Retrieval}
\noindent Open-set learning aims to recognize or retrieve samples from categories that are unavailable during training. Early studies mainly focused on open-set recognition~\cite{scheirer2012toward,geng2020recent}, while more recent efforts have extended this paradigm to retrieval tasks under semantic shifts. Building upon this line of research, several recent works have further explored open-set 3D retrieval. Representative methods improve retrieval generalization through topology modeling or foundation-model-based semantic enhancement. For example, HGM$^2$R~\cite{feng2023hypergraph} constructs hypergraphs over multimodal 3D representations to capture high-order relationships for open-set 3D object retrieval, whereas DAC~\cite{wang2025describe} combines CLIP with language models for multi-view semantic enhancement, and CLIP-AdaM~\cite{he2025clip} employs lightweight adapters to aggregate and adapt multi-view CLIP features for open-set 3D object retrieval. Despite these advances, existing open-set retrieval methods primarily focus on single-modal settings, particularly 3D retrieval, leaving open-set 2D-3D cross-modal retrieval largely unexplored. Compared with these existing open-set retrieval tasks, open-set 2D--3D retrieval must simultaneously address the modality gap and semantic shifts, making it substantially more challenging.
%\subsection{Test-Time Adaptation}
%\noindent Test-Time Adaptation (TTA) aims to improve model robustness under target-domain distribution shifts during inference. Conventional TTA methods usually adapt models through entropy minimization, pseudo-label learning, self-training, or test-time normalization, which often require updating model parameters or statistics. Recently, training-free TTA has attracted increasing attention by keeping model parameters frozen and performing adaptation in the feature or output space, avoiding gradient back-propagation during inference. This paradigm is efficient and practical for deployment, but it has been mainly studied in classification or recognition tasks. Different from existing training-free TTA methods, TeDiff focuses on open-set 2D-3D cross-modal retrieval, where unseen-category shifts and cross-modal discrepancies jointly affect retrieval reliability. TeDiff improves test-time retrieval by adapting gallery and query representations without parameter updates during inference.

\begin{figure*}[t]
\centering
\includegraphics[width=1.0\textwidth]{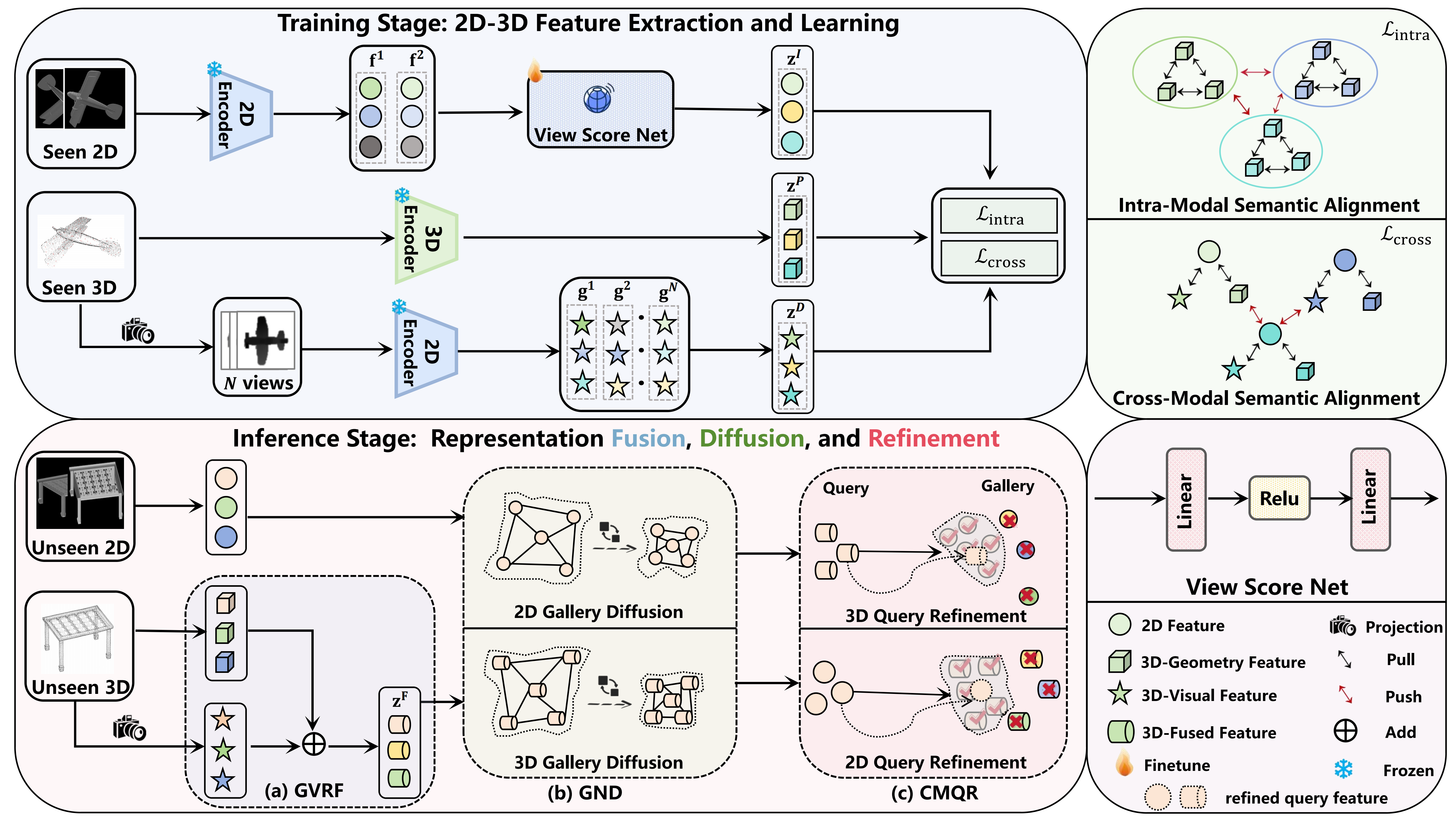}
\caption{
Overview of our framework. During training, image features are aligned with both point cloud geometric features and visual-domain features to learn cross-modal representations. During inference, (a) Geometry-Visual Representation Fusion (GVRF) integrates the geometric and visual-domain features into more discriminative 3D embeddings. (b) Gallery Neighborhood Diffusion (GND) enhances gallery representations by propagating features over a similarity-aware neighborhood graph, while (c) Cross-Modal Query Refinement (CMQR) updates query representations using informative cross-modal neighbors from the diffused gallery.
}
\label{fig2}
\end{figure*}

\section{Methodology}
\subsection{Problem Formulation and Overview}
\noindent
\textbf{Problem Formulation.} Open-set 2D--3D cross-modal retrieval aims to learn a shared embedding space that aligns 2D and 3D representations from the seen categories while generalizing to unseen categories. Formally, the training set is defined as
$\mathcal{D}_{\mathrm{train}}
=
\{(\mathbf{I}_i,\mathbf{P}_i,y_i)\}_{i=1}^{N_{\mathrm{train}}}$,
where $\mathbf{I}_i$ and $\mathbf{P}_i$ denote an image and its corresponding
3D object, $y_i\in\mathcal{C}_{\mathrm{seen}}$ is the label, $\mathcal{C}_{\mathrm{seen}}$ denotes the set of seen categories, and $N_{\mathrm{train}}$ is the number of training samples. During inference, the model is evaluated on the test set
$\mathcal{D}_{\mathrm{test}}
=
\{(\mathbf{I}_j,\mathbf{P}_j,y_j)\}_{j=1}^{N_{\mathrm{test}}}$,
where $y_j\in\mathcal{C}_{\mathrm{unseen}}$ is the label,
$\mathcal{C}_{\mathrm{unseen}}$ denotes the unseen category set, and
$N_{\mathrm{test}}$ is the number of test samples.
Note that
$\mathcal{C}_{\mathrm{seen}}$ and
$\mathcal{C}_{\mathrm{unseen}}$
are non-overlapping category sets, \emph{i.e.},
$\mathcal{C}_{\mathrm{seen}}\cap
\mathcal{C}_{\mathrm{unseen}}
=\varnothing$. 
The test set comprise a query set $\mathcal{D}_q$ and a gallery set $\mathcal{D}_g$, containing $N_q$ and $N_g$ instances, respectively, where $N_{\mathrm{test}} = N_g = N_q$. For 2D to 3D (I2P) retrieval, images serve as the query set
$\mathcal{D}_q$ and 3D objects serve as the gallery set
$\mathcal{D}_g$, whereas their roles are reversed for
3D to 2D (P2I) retrieval. 
This protocol evaluates a model's cross-modal generalization ability on unseen categories.

\noindent
\textbf{Overview.} Figure~\ref{fig2} provides an overview of our framework. During \emph{training}, we enforce intra-modal semantic alignment among same-category samples within each modality branch, together with cross-modal alignment between image embeddings and point cloud embeddings. 
During \emph{inference}, Geometry-Visual Representation Fusion (GVRF) first fuses point cloud geometric features with view-based visual features to obtain more discriminative 3D embeddings. Then,  for each retrieval direction, Gallery Neighborhood Diffusion (GND) constructs a neighborhood graph over the gallery features of the target modality and propagates features over this graph, thereby improving the structural consistency of gallery representations. 
Finally, Cross-Modal Query
Refinement (CMQR) refines each query representation by aggregating features from its most relevant cross-modal neighbors, thereby improving the consistency between query and gallery representations.

\subsection{2D-3D Feature Extraction and Learning}

%To learn discriminative representations that generalize to unseen categories in open-set 2D-3D cross-modal retrieval, we jointly enforce semantic alignment among same category samples within each representation branch and cross-modal semantic alignment between image representations and both point cloud geometric and view-based visual representations, thereby constructing an initial shared embedding space.
\noindent
\textbf{Feature Extraction.}
Following prior 2D-3D cross-modal retrieval methods~\cite{feng2023rono,gan2024dac}, we randomly sample two image views $\{\mathbf{I}_i^{(1)}, \mathbf{I}_i^{(2)}\}$ for each point cloud $\mathbf{P}_i$. 
First, we encode 2D images. Since different viewpoints provide complementary semantic information, simple feature averaging may introduce noisy or less informative visual cues~\cite{feng2018gvcnn,wei2020view}. Therefore, we employ a lightweight View Score Network $\psi: \mathbb{R}^d \to \mathbb{R}$, which is instantiated as a two-layer MLP (see Fig.~\ref{fig2}), to estimate scores for adaptively aggregating view features. Specifically, each image view is first encoded by a frozen visual encoder $\mathcal{F}_I$, yielding $\mathbf{f}_i^{(m)} = \mathcal{F}_I(\mathbf{I}_i^{(m)})$ for $m \in \{1,2\}$. These features are then fed into View Score Network $\psi(\cdot)$ to estimate their unnormalized importance scores ${s}_i^{(m)} = \psi(\mathbf{f}_i^{(m)})$. 
The scores are normalized via a standard softmax function to obtain view weights $w_i^{(m)}$. Finally, the global 2D  representation is computed through weighted aggregation: $\mathbf{z}_i^I
=
\sum_{m=1}^{2} w_i^{(m)}\mathbf{f}_i^{(m)}$.

\iffalse
\hxw{Then, we encode the 3D point clouds.
To comprehensively encode the input point clouds, we propose to integrate two complementary representational spaces: the native 3D coordinate space and the projected 2D image space.
For the 3D geometry branch, we adopt a pre-trained point cloud encoder $\mathcal{F}_P$ to extract geometric features directly from raw coordinates, denoted as $\mathbf{z}_i^P = \mathcal{F}_P(\mathbf{P}_i)$.
To obtain complementary geometric cues from the 2D image domain, we construct an auxiliary projection-based branch. Specifically, we project the point cloud from $N$ predefined viewpoints into depth maps, yielding $\{\mathbf{L}_i^{(n)}\}_{n=1}^{N}$. This shading strategy deliberately emphasizes shape-dependent structural cues while suppressing texture-dependent variations, ensuring that the encoded features reflect geometry rather than appearance. These views are then encoded by a visual encoder $\mathcal{F}_I$, and the final visual-domain representation is obtained by averaging the view-wise features:
\begin{equation}
    \mathbf{z}_i^V = \frac{1}{N}\sum_{n=1}^{N} \mathcal{F}_I(\mathbf{L}_i^{(n)}).
\end{equation}
By integrating this branch, we effectively leverage the rich priors embedded in pre-trained visual foundation models. This provides not only complementary 2D projected geometry but also facilitates stronger cross-modal alignment between the 3D coordinate space and the 2D image space.
}  
\fi

To comprehensively encode the input point clouds, we propose to integrate two complementary representational spaces: the native 3D coordinate space and the projected 2D image space.
%Then, we encode the 3D point clouds. To comprehensively encode the input point clouds, we propose to integrate two complementary representational spaces: the native 3D coordinate space and the projected 2D visual space.
For the 3D geometry branch, we adopt a pre-trained point cloud encoder $\mathcal{F}_P$ to extract geometric features directly from raw coordinates, denoted as $\mathbf{z}_i^P = \mathcal{F}_P(\mathbf{P}_i)$.
To obtain complementary visual cues from the 2D image domain, we construct an auxiliary projection-based branch. Specifically, we project the point cloud from $N$ predefined viewpoints to
generate shaded depth views~\cite{zhu2023pointclip}, denoted by
$\{\mathbf{L}_i^{(n)}\}_{n=1}^{N}$. These views are then encoded by a visual encoder $\mathcal{F}_I$, and the final visual-domain representation is obtained by averaging the view-wise features:$ \mathbf{z}_i^V = \frac{1}{N}\sum_{n=1}^{N} \mathcal{F}_I(\mathbf{L}_i^{(n)}).$
By integrating this branch, we effectively leverage the rich priors embedded in pre-trained visual foundation models. This provides not only complementary 2D projected geometry but also facilitates stronger cross-modal alignment between the 3D coordinate space and the 2D image space.

\noindent
\textbf{Intra-Modal Semantic Alignment.}
To improve the discriminability of each modality, we align same-category samples within the image ($I$), point cloud ($P$), and projected depth ($D$) branches, respectively.
%\hxw{To improve the discriminability of each modality, we align same-category samples within the image (I), point cloud (P), and projected depth (D) branches, respectively}. 
For each branch $M \in\{I,P,D\}$, the alignment objective~\cite{khosla2020supervised} is defined as:

\begin{equation}
\mathcal{L}^{M} = -\frac{1}{B}\sum_{i=1}^{B} \frac{1}{|\mathcal{P}(i)|} \sum_{j\in\mathcal{P}(i)} \log \frac{\exp\left(s_{ij}^M/\tau\right)}{\sum_{k\in\mathcal{A}(i)} \exp\left(s_{ik}^M/\tau\right)},
\end{equation}
%\hxw{where $B$ is the mini-batch size, $\mathcal{P}(i)$ contains the indices of the same-label as anchor $i$, $\mathcal{A}(i)$ contains all candidate indices excluding $i$,$s_{ij}^M$ denotes the cosine similarity between $\ell_2$-normalized embeddings $\mathbf{z}_i^M$ and $\mathbf{z}_i^M$ in branch $M$, and $\tau$ denotes the temperature parameter}. 
\noindent
where $B$ is the mini-batch size, $\mathcal{P}(i)$ contains the indices of the same-label as anchor $i$, $\mathcal{A}(i)$ contains all candidate indices excluding $i$,$s_{ij}^M$ denotes the cosine similarity between $\ell_2$-normalized embeddings $\mathbf{z}_i^M$ and $\mathbf{z}_j^M$ in branch $M$, and $\tau$ denotes the temperature parameter.
% Here, $\mathcal{A}(i)$ contains all candidate indices excluding $i$, and $\mathcal{P}(i)$ contains the indices of same-label positives. 

The overall intra-modal semantic alignment loss is formulated as:
\begin{equation}
    \mathcal{L}_{\mathrm{intra}} = \mathcal{L}^{I} + \mathcal{L}^{P} + \mathcal{L}^{D}.
\end{equation}

\noindent
\textbf{Cross-Modal Semantic Alignment.}
To establish semantic alignment across heterogeneous modalities, we introduce a bidirectional cross-modal contrastive objective to align the image representations with both point cloud geometric and depth representations. 
Taking the image and point cloud as an example, the loss is formulated as:
\begin{equation}
\begin{aligned}
\mathcal{L}^{IP} =
-\frac{1}{2B}\sum_{i=1}^{B}
\Bigg(
&\log
\frac{\exp\left((\mathbf{z}_i^I)^\top\mathbf{z}_i^P/\tau\right)}
{\sum_{j=1}^{B}\exp\left((\mathbf{z}_i^I)^\top\mathbf{z}_j^P/\tau\right)}
\\
+
&\log
\frac{\exp\left((\mathbf{z}_i^P)^\top\mathbf{z}_i^I/\tau\right)}
{\sum_{j=1}^{B}\exp\left((\mathbf{z}_i^P)^\top\mathbf{z}_j^I/\tau\right)}
\Bigg).
\end{aligned}
\end{equation}

In parallel, the image and projected depth feature alignment loss $\mathcal{L}^{ID}$ is obtained analogously. The overall cross-modal alignment objective is defined as:
\begin{equation}
\mathcal{L}_{\mathrm{cross}} =
\mathcal{L}^{IP}
+
\mathcal{L}^{ID}.
\end{equation}

Finally, the overall training objective is given by:
\begin{equation}
\mathcal{L}_{\mathrm{train}}
=
\mathcal{L}_{\mathrm{intra}}
+
\lambda\mathcal{L}_{\mathrm{cross}},
\end{equation}
where $\lambda$ balances the contributions of the intra-modal and cross-modal alignment objectives.

The training objective provides a shared embedding space for cross-modal retrieval. Since unseen categories are unavailable during training, TeDiff applies the modules described below at test time to exploit the available 2D and 3D representations from these categories and improve retrieval.

\subsection{Geometry-Visual Representation Fusion}
Point cloud features encode geometry but lack semantic richness for 2D image matching~\cite{liu2023openshape,zhou2025cross}. To address this, we fuse them with visual depth features extracted from multi-view depth maps of point clouds using a modern pre-trained CLIP~\cite{radford2021learning}, which provides strong 2D semantic visual priors. The final representation is a weighted sum of geometric and depth embeddings, balancing structural fidelity and semantic awareness.
%\hxw{Point cloud features encode geometry but lack semantic richness for 2D image matching~\cite{zhou2025cross}.To address this, we fuse them with visual depth features extracted from multi-view depth maps of point clouds using a modern pre-trained CLIP~\cite{radford2021learning}, which provides strong 2D semantic visual priors.The final representation is a weighted sum of geometric and depth embeddings, balancing structural fidelity and semantic awareness.}

Specifically, for each 3D object $\mathbf{P}_u$, we extract projected depth features $\{\mathbf{g}_u^{n}\}_{n=1}^{N}$ from its $N$ views. The final visual feature is obtained through average pooling:
\begin{equation}
\mathbf{z}_u^D
=
\frac{1}{N}
\sum_{n=1}^{N}
\mathbf{g}_u^{n}.
\end{equation}

Given the geometric embedding $\mathbf{z}_u^P$ and visual depth embedding $\mathbf{z}_u^D$ of $\mathbf{P}_u$, the fused representation is computed as:
\begin{equation}
\mathbf{z}_u^F
=
\alpha\mathbf{z}_u^P
+
(1-\alpha)\mathbf{z}_u^D,
\end{equation}
where $\alpha\in[0,1]$ controls the relative contributions of geometric and visual depth information. Afterwards, $\mathbf{z}_u^F$ is $\ell_2$-normalized to maintain unit scale for similarity computation.

\subsection{Gallery Neighborhood Diffusion}

\noindent
Under semantic shifts from seen to unseen categories, the global cross-modal alignment learned on seen categories becomes less reliable. However, unseen gallery features still contain informative local neighborhoods.~\cite{yang2021exploiting,chen2025smoothness} 
We exploit these neighborhoods by constructing a similarity-aware graph and performing weighted feature diffusion, thereby improving gallery structural consistency while downweighting unreliable connections.

For each retrieval direction, GND operates exclusively on the gallery modality. For example, in 2D to 3D retrieval, diffusion is applied only to the 3D gallery features, while the 2D query features are \emph{not} included in the diffusion graph. 
Given a 3D gallery feature matrix $\mathbf{G}=[\mathbf{z}_1^F,\mathbf{z}_2^F,\ldots,\mathbf{z}_{N_g}^F]^\top \in\mathbb{R}^{N_g\times d}$, where $d$ is the embedding dimension, and each row is an $\ell_2$-normalized gallery embedding. 
We compute the cosine similarity matrix $\mathbf{S}=\mathbf{G}\mathbf{G}^{\top}$ and construct a local graph by preserving the top-$K$ nearest neighbors for each gallery sample indexed by $r\in\{1,\ldots,N_g\}$:
\begin{equation}
\mathcal{N}_g(r) = \operatorname{TopK} \left( \{ S_{rv} \}_{v \in \{1, \dots, N_g\}}, \, K \right)
\end{equation}
%Here, $S_{rv}$ denotes the cosine similarity between gallery samples $r$ and $v$, and $\mathcal{N}_g(r)$ contains the indices of the top-$K$ nearest neighbors of sample $r$. With self-loops included, each feature aggregates information from itself and its $(K-1)$ nearest neighbors.
Here, $S_{rv}$ is the cosine similarity between gallery samples $r$ and $v$, and $\mathcal{N}_g(r)$ contains the selected indices $v$ of the top-$K$ samples most similar to $r$, including $v=r$.

To suppress noisy or semantically irrelevant neighbors retrieved under severe distribution shifts, we introduce a similarity-aware affinity graph to adaptively weight neighborhood contributions. The affinity between gallery sample $\mathbf{z}_r^F$ and its neighbor $\mathbf{z}_v^F$ is defined as:
\begin{equation}
    A_{rv} = \begin{cases}
    \dfrac{\exp(S_{rv}/\tau_d)}{\sum\limits_{l\in\mathcal{N}_g(r)} \exp(S_{rl}/\tau_d)}, & v\in\mathcal{N}_g(r), \\[15pt]
    0, & \text{otherwise},
    \end{cases}
\end{equation}
where $A_{rv}$ denotes the normalized affinity weight assigned to gallery neighbor $v$ when updating sample $r$, and $\tau_d$ is the diffusion temperature. These weights form the affinity matrix
$\mathbf{A}\in\mathbb{R}^{N_g\times N_g}$.
Subsequently, feature information is propagated through iterative diffusion. Let $\mathbf{H}^{(0)} = \mathbf{G}$ be the initial gallery matrix. At the $t$-th step, the feature matrix is updated as:
\begin{equation}
    \mathbf{H}^{(t+1)} = \operatorname{Norm} \left( \mathbf{A} \mathbf{H}^{(t)} \right),
\end{equation}
where $\operatorname{Norm}(\cdot)$ denotes row-wise $\ell_2$ normalization. Equivalently, from a local node perspective, let $\mathbf{h}_r^{(t)}$ denote the feature of sample $\mathbf{z}_r^F$ at step $t$. This matrix multiplication dictates that each sample explicitly aggregates information from its valid neighbors:
\begin{equation}
    \mathbf{h}_r^{(t+1)} = \sum_{v \in \mathcal{N}_g(r)} A_{rv} \mathbf{h}_v^{(t)},
\end{equation}

Through this repeated weighted aggregation, reliable local structures are reinforced, making semantically related samples more compact and coherent in the embedding space. After $T$ diffusion iterations, the optimized representation is obtained as $\widetilde{\mathbf{G}} = \mathbf{H}^{(T)}$.

%In summary, this strategy effectively suppresses unreliable neighborhood connections and enhances the structural consistency of gallery representations. The refined gallery representations provide a more reliable basis for the subsequent cross-modal query refinement stage under open-set semantic shifts.

\subsection{Cross-Modal Query Refinement}
\noindent
Although GND enhances the local structural consistency of gallery
representations, the query representations are not explicitly adapted to the diffused gallery space under cross-modal semantic shifts~\cite{li2025test,wang2025teda}. To reduce this mismatch, we refine \emph{each query} by aggregating features from its most relevant cross-modal neighbors in the diffused gallery.

Let $\mathbf{q}_a\in\mathbb{R}^{d}$ denote the feature of the $a$-th 2D query $\mathbf{z}_a^I$, and let
$\widetilde{\mathbf{G}}\in\mathbb{R}^{N_g\times d}$ denote the diffused
gallery feature matrix. 
For query $\mathbf{q}_a$, we compute the
cross-modal similarity with all gallery features as:
\begin{equation}
\mathbf{s}_a^{qg} = \mathbf{q}_a\widetilde{\mathbf{G}}^\top = [s_{a1}^{qg}, s_{a2}^{qg}, \dots, s_{aN_g}^{qg}],
\end{equation}

For each query indexed by $a\in\{1,\ldots,N_q\}$, we select its Top-$K_q$
nearest neighbors from the diffused gallery:
\begin{equation}
\mathcal{N}_{q}(a) = \operatorname{TopK} \left( \{ s_{ab}^{qg} \}_{b \in \{1, \dots, N_g\}},K_q \right) .
\end{equation}

The refined query representation is then obtained by aggregating the
corresponding diffused gallery features:
\begin{equation}
 \mathbf{q}_a^{\mathrm{ref}}
=
\operatorname{Norm}
\left(
\frac{1}{K_q}
\sum_{c\in\mathcal{N}_q(a)}
\widetilde{\mathbf{z}}_c^F
\right),
\end{equation}
where $s_{ab}^{qg}$ denotes the similarity between 2D query $\mathbf{q}_a$ and
3D gallery feature $\widetilde{\mathbf{z}}_b$, $K_q$ is the number of selected gallery neighbors and $\widetilde{\mathbf{z}}_c^F$ denotes the diffused feature of the selected gallery neighbor indexed by $c$.

\section{Experiments and Results}

\subsection{Experimental Settings}

\noindent
\textbf{Datasets and Evaluation Protocols.} We evaluate TeDiff on three newly constructed open-set benchmarks: OS-MN10-CMR, OS-MN40-CMR, and OS-ABO21-CMR. Their dataset statistics are summarized in Table~\ref{tab:data_split}. Following standard protocols~\cite{gan2024dac}, we report the mean Average Precision (mAP) as the evaluation metric.

\begin{table}[ht]
\centering
\renewcommand{\arraystretch}{1.15}
\begin{tabular}{lcccc}  % 第一列仍为 l
\toprule
\multicolumn{1}{c}{\textbf{Datasets}} & \textbf{Seen} & \textbf{Unseen} & \textbf{Train} & \textbf{Test} \\  % 单独让Dataset居中
\midrule
OS-MN10-CMR & 2 & 8 & 1,481 & 3,418 \\
OS-MN40-CMR & 8 & 32 & 2,821 & 9,487 \\
OS-ABO21-CMR & 4 & 17 & 1,082 & 5,557 \\
\bottomrule
\end{tabular}
\caption{Open-set 2D-3D dataset statistics.}
\label{tab:data_split}
\end{table}

\noindent
\textbf{Implementation Details.}
All experiments are conducted on single NVIDIA RTX 3090 GPU. We use frozen  pre-trained CLIP ViT-B/16~\cite{radford2021learning} and OpenCLIP ViT G/14~\cite{cherti2023reproducible} visual encoders for the two backbone settings. PointBERT~\cite{yu2022point}, initialized with the corresponding ULIP~\cite{xue2024ulip} pretrained weights, is adopted to extract point cloud features. For each 3D object, $N=10$ views are processed by the same frozen visual encoder to extract visual features. All features are projected into a shared 256-dimensional embedding space. Models are trained for 120 epochs using Adam~\cite{kingma2014adam} with a batch size of 128 and an initial learning rate of $1\times10^{-3}$. The temperature parameters $\tau$ and $\tau_d$ are set to 0.1. $\alpha$ = 0.5. $K$ and $K_q$ are set to 25. $T$ is set 5.

\noindent
\textbf{Comparison Methods.}
We compare TeDiff with 12 representative baselines divided into two groups. Group I comprises seven text-image cross-modal retrieval methods spanning diverse learning settings: AGAH~\cite{gu2019adversary}, DSCMR~\cite{zhen2019deep}, DAGNN~\cite{qian2021dual}, UCCH~\cite{hu2022unsupervised}, DNpH~\cite{qin2024deep}, NRCH~\cite{wang2024robust}, and RSCL~\cite{qin2026robust}. Group II comprises five methods developed for 2D--3D retrieval or robust 2D--3D learning: CLF~\cite{jing2021cross}, HOPE~\cite{zhang2024hope}, RONO~\cite{feng2023rono}, DAC~\cite{gan2024dac}, and NRCL~\cite{Yang2025Noise-Robust}.
All methods are evaluated with the same pretrained backbones, identical seen/unseen splits, and the same retrieval protocol.
%Since existing methods are not specifically designed for open-set cross-modal retrieval, we adapt all baselines to our evaluation setting. For baselines containing task-specific components that rely on assumptions unavailable in our setting, we disable only these components while retaining their core retrieval frameworks. All methods use the same pretrained backbones, seen/unseen category splits, and I2P/P2I retrieval protocol.

\begin{table*}[t]
\centering
\renewcommand{\arraystretch}{1.0}
\setlength{\tabcolsep}{9.5pt}
\small

\begin{tabular}{cc|ccc|ccc|ccc}
\toprule
\multirow{2.5}{*}{\textbf{Methods}} &
\multirow{2.5}{*}{\textbf{Venue}} &
\multicolumn{3}{c|}{\textbf{OS-MN10-CMR}} &
\multicolumn{3}{c|}{\textbf{OS-MN40-CMR}} &
\multicolumn{3}{c}{\textbf{OS-ABO21-CMR}} \\
\cmidrule(lr){3-5}
\cmidrule(lr){6-8}
\cmidrule(lr){9-11}
& & I2P & P2I & Mean & I2P & P2I & Mean & I2P & P2I & Mean \\
\midrule

AGAH & ICMR'19
& 27.50 & 24.85 & 26.18
& 15.20 & 15.40 & 15.30
& 31.75 & 32.78 & 32.26 \\

DSCMR & CVPR'19
& 31.89 & 24.84 & 28.37
& 20.71 & 16.62 & 18.66
& 37.76 & 33.25 & 35.50 \\

DAGNN & AAAI'21
& 25.57 & 22.56 & 24.06
& 15.68 & 16.72 & 16.20
& 33.74 & 31.70 & 32.72 \\

UCCH & TPAMI'22
& 51.06 & 48.18 & 49.62
& 35.86 & 35.26 & 35.56
& 44.49 & 40.88 & 42.69 \\

DNpH & TMM'24
& 26.14 & 25.01 & 25.57
& 17.70 & 17.10 & 17.40
& 30.54 & 33.70 & 32.12 \\

NRCH & ACM MM'24
& 49.83 & 46.71 & 48.27
& 36.43 & 35.10 & 35.77
& 45.88 & 43.85 & 44.87 \\

RCSL& AAAI'26
& 49.63  & 46.33 & 47.98
& 33.88 & 32.28  &  33.08
& 50.07 & 45.51 & 47.79 \\
\midrule

CLF& CVPR'21
& 26.15 & 26.07 & 26.11
& 18.76 & 18.95 & 18.86
& 36.33 & 37.32 & 36.82 \\

RONO& CVPR'23
& 25.73 & 24.46 & 25.09
& 20.32 & 20.63 & 20.47
& 26.32 & 32.49 & 29.41 \\

HOPE& TPAMI'23
& 27.45 & 21.86 & 24.66
& 17.09 & 18.00 & 17.55
& 34.76 & 31.25 & 33.00 \\

DAC& ACM MM'24
& 40.38 & 40.49 & 40.43
& 20.10 & 20.60 & 20.35
& 48.39 & 47.53 & 47.96 \\

NRCL& ACM MM'25
& 25.17 & 24.89 & 25.03
& 16.91 & 16.61 & 16.76
& 36.22 & 31.41 & 33.82 \\

\midrule

\rowcolor{gray!15}
\textbf{TeDiff (ViT-B)} & --
& \underline{74.46} & \underline{73.50} & \underline{73.98}
& \underline{61.88} & \underline{60.74} & \underline{61.31}
& \underline{62.94} & \underline{63.27} & \underline{63.10} \\

\rowcolor{gray!15}
\textbf{TeDiff (ViT-G)} & --
& \textbf{76.80} & \textbf{76.07} & \textbf{76.43}
& \textbf{63.57} & \textbf{64.38} & \textbf{63.98}
& \textbf{69.29} & \textbf{67.22} & \textbf{68.26} \\

\bottomrule
\end{tabular}
\caption{
Performance comparison with state-of-the-art methods on three open-set 2D-3D retrieval benchmarks.
The best results are shown in \textbf{bold}, and the second-best results are \underline{underlined}.
}
\label{tab:sota}

\end{table*}

\subsection{Main Result}
Table~\ref{tab:sota} compares TeDiff with representative state-of-the-art methods on three open-set 2D-3D retrieval benchmarks. TeDiff consistently achieves the best performance across all datasets and both retrieval directions, demonstrating strong generalization to unseen categories. Using the same ViT-B backbone as prior methods, TeDiff improves the mean mAP by \textbf{24.36\%}, \textbf{25.54\%}, and \textbf{15.14\%} over the best competing method on OS-MN10-CMR, OS-MN40-CMR, and OS-ABO21-CMR, respectively. These substantial gains stem from TeDiff's effective alleviation of the open-set challenge, which is largely overlooked by existing methods. The consistent improvements across both synthetic and real-world benchmarks further demonstrate the effectiveness of TeDiff. Furthermore, replacing ViT-B with the larger ViT-G consistently yields additional performance gains, showing that TeDiff can effectively leverage stronger pretrained representations while maintaining excellent generalization to unseen categories. 

\subsection{Analysis}
% We conduct main, ablation, module, efficiency, and sensitivity analyses to dissect our method. 

\iffalse
Unless stated otherwise, all results are reported on OS-MN40-CMR. Additional
experiments evaluating the View Score Net and similarity-aware affinity
graph, together with an analysis of diffusion steps, are provided in the
\textbf{supplementary material}.
\fi

\begin{figure}[ht]
\centering
\includegraphics[width=\linewidth]{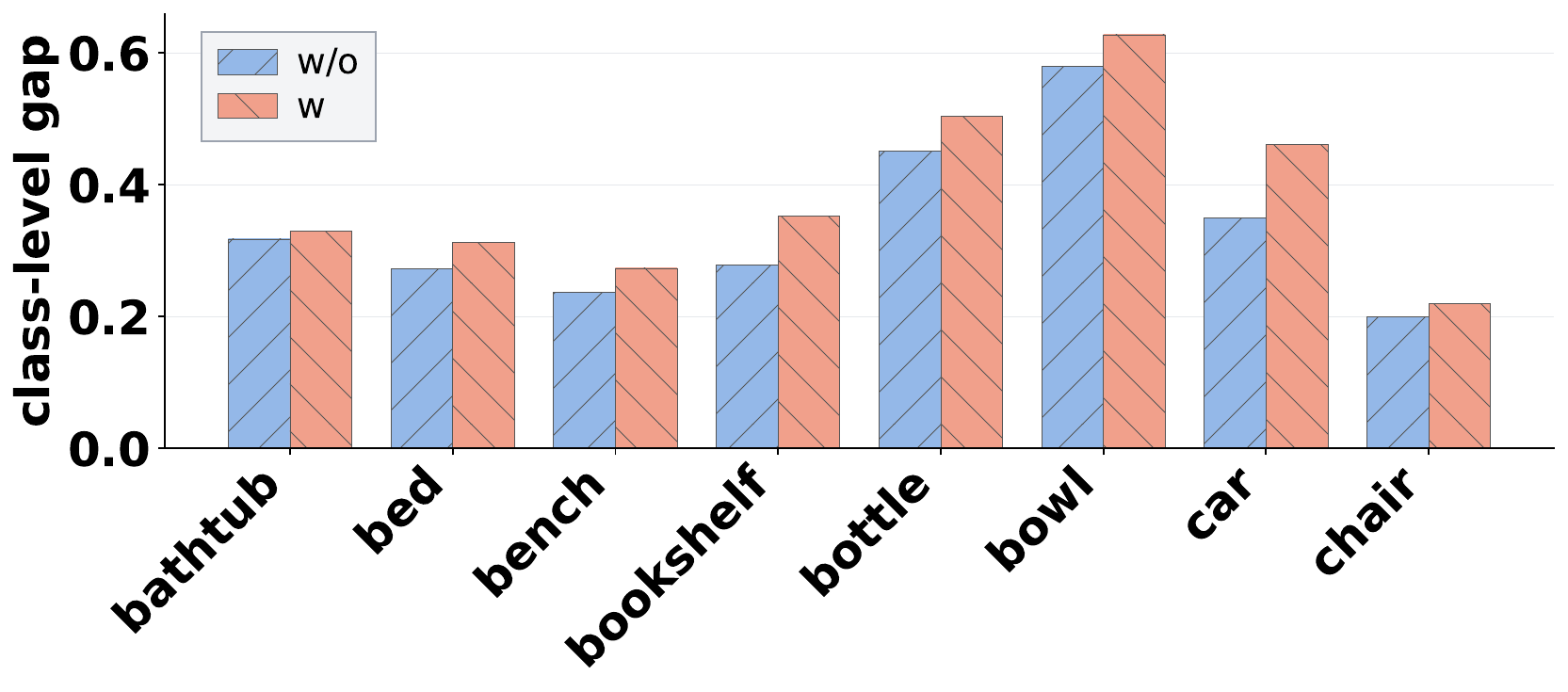}
\caption{Comparison of the class-level cross modal gap without and with GVRF.
Results are reported over first eight unseen categories. Larger values indicate better separability between same class and different class 2D-3D pairs.}
\label{fig:vis_ablation}
\end{figure}

\noindent\textbf{Ablation Study and Module Analysis.}
Table~\ref{tab:ablation} presents the effectiveness of each component. The baseline consists only of the cross-modal representation learning module, without GVRF, GND, or CMQR, and generalizes poorly to unseen categories under the open-set setting.
By incorporating GVRF, the mean mAP consistently improves across all three benchmarks, bringing absolute gains of +4.22\%, +4.77\%, and +4.90\%, respectively. This result indicates that fusing geometric and visual information produces more discriminative 3D representations for open-set retrieval. As illustrated in Fig.~\ref{fig:vis_ablation}, GVRF enlarges the class-level cross-modal gap, improving the separability between same class and different class 2D-3D pairs.

\begin{figure}[ht]
\centering
\includegraphics[width=\linewidth]{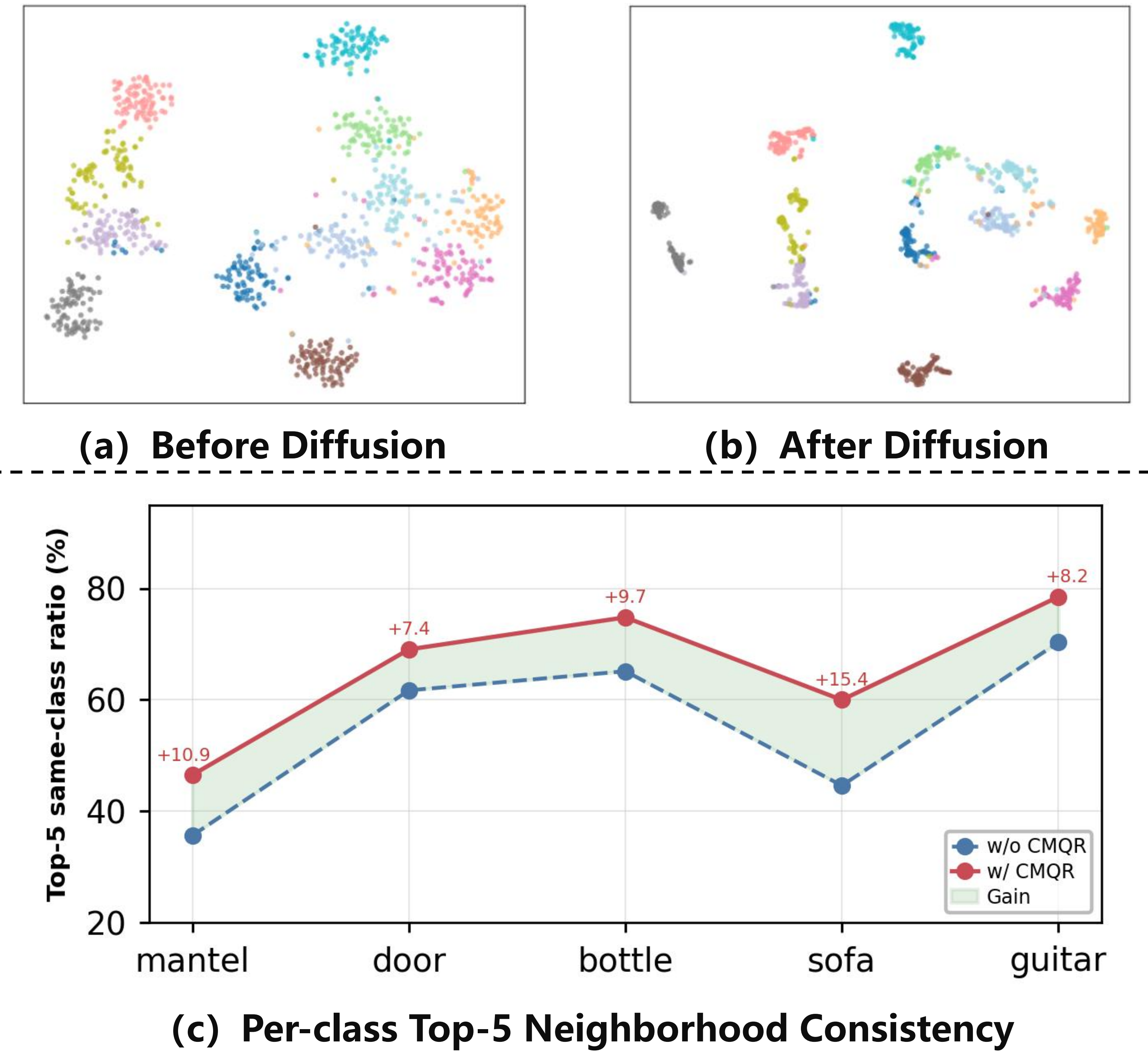}
\caption{
Visualization of GND and CMQR.
t-SNE visualizations of the first 12 unseen categories in the image gallery: (a) before GND, (b) after GND.
(c) Top-5 same-class neighborhood ratio before and after CMQR across five randomly selected unseen categories.
}
\label{fig:GND_cmqr}
\end{figure}

Further incorporating GND brings additional retrieval improvements, with substantial boosts of +9.80\% and +10.08\% on OS-MN10-CMR and OS-MN40-CMR. By propagating features over a similarity-aware neighborhood graph, GND mitigates feature fragmentation caused by semantic shifts and enhances the structural consistency of the embedding space. As shown by the t-SNE~\cite{van2008visualizing} visualizations in Fig.~\ref{fig:GND_cmqr}(a) and (b), unseen gallery features become more compact after GND, confirming improved local structural consistency during inference.

Finally, CMQR further improves retrieval by adapting query representations to the diffused gallery structure, yielding gains of 8.50\%, 6.66\%, and 5.44\% on the three datasets. As shown in Fig.~\ref{fig:GND_cmqr}(c), CMQR consistently increases the Top-5 same-class neighborhood ratio, demonstrating improved the consistency of cross-modal gallery and query.

\begin{table}[t]
\centering
\footnotesize
\renewcommand{\arraystretch}{1.08}
\setlength{\tabcolsep}{3pt}

\begin{tabular}{lcccccc}
\toprule

\textbf{Backbone}
&
\textbf{GVRF}
&
\textbf{GND}
&
\textbf{CMQR}
&
\textbf{MN10}
&
\textbf{MN40}
&
\textbf{ABO21}
\\

\midrule

\multirow{4}{*}{ViT-B}
& $\times$     & $\times$     & $\times$     & 51.46 & 39.80 & 50.41 \\
& $\checkmark$ & $\times$     & $\times$     & 55.68 & 44.57 & 55.31 \\
& $\checkmark$ & $\checkmark$ & $\times$     & 65.48 & 54.65 & 57.66 \\
%& $\checkmark$ & $\times$ & $\checkmark$      & 68.59 & 54.02 & 59.86 \\
& \cellcolor{gray!15}$\checkmark$ 
& \cellcolor{gray!15}$\checkmark$ 
& \cellcolor{gray!15}$\checkmark$ 
& \cellcolor{gray!15}\textbf{73.98}
& \cellcolor{gray!15}\textbf{61.31}
& \cellcolor{gray!15}\textbf{63.10} \\

\midrule

\multirow{4}{*}{ViT-G}
& $\times$     & $\times$     & $\times$     & 55.32 & 42.65 & 55.69 \\
& $\checkmark$ & $\times$     & $\times$     & 57.79 & 45.96 & 59.37 \\
& $\checkmark$ & $\checkmark$ & $\times$     & 70.66 & 56.50 & 64.82 \\
%& $\checkmark$ & $\times$ & $\checkmark$      & 68.11 & 56.31 & 65.69 \\
& \cellcolor{gray!15}$\checkmark$ 
& \cellcolor{gray!15}$\checkmark$ 
& \cellcolor{gray!15}$\checkmark$ 
& \cellcolor{gray!15}\textbf{76.43}
& \cellcolor{gray!15}\textbf{63.98}
& \cellcolor{gray!15}\textbf{68.26} \\

\bottomrule
\end{tabular}
\caption{
Ablation study of the proposed components on three open-set 2D-3D retrieval benchmarks.
}
\label{tab:ablation}
\end{table}

\noindent
\textbf{Analysis on Fusion Strategy.}
We evaluate three fusion strategies for combining geometric and projected visual features: concatenation fusion (\textit{Concat.}), attention fusion (\textit{Attention.}), and elementwise addition (\textit{Add.}). As shown in Table~\ref{tab:fusion_strategy}, our fusion strategy consistently delivers the best performance under both backbones. With ViT-B, it achieves a mean mAP of 73.98\%, outperforming concatenation by 4.61\% and attention fusion by 6.56\%. The gain is even more pronounced with ViT-G, where our method reaches 76.43\% mean mAP, exceeding the best competing strategy by 4.01\%. 

\begin{table}[ht]
\centering
\renewcommand{\arraystretch}{1.0}
\setlength{\tabcolsep}{9pt}
\small
\begin{tabular}{l l c c c}
\toprule
Backbone &Strategy & I2P & P2I & Mean \\
\midrule
\multirow{3}{*}{ViT-B}
& \textit{Concat.} & 67.31 & 71.44 & 69.37 \\
& \textit{Attention.} & 66.85 & 67.99 & 67.42 \\
& \cellcolor{gray!15}\textit{Add.} & \cellcolor{gray!15} \cellcolor{gray!15}\textbf{74.46} & \cellcolor{gray!15}\textbf{73.50} & \cellcolor{gray!15}\textbf{73.98} \\
\midrule
\multirow{3}{*}{ViT-G}
& \textit{Concat.} & 58.26 & 62.01 & 60.14 \\
& \textit{Attention.} & 71.18 & 73.66 & 72.42 \\
& \cellcolor{gray!15}\textit{Add.} & \cellcolor{gray!15}\textbf{76.80} & \cellcolor{gray!15}\textbf{76.07} & \cellcolor{gray!15}\textbf{76.43} \\
\bottomrule
\end{tabular}
\caption{
Comparison of different fusion strategies on OS-MN10-CMR.
}
\label{tab:fusion_strategy}
\end{table}

\noindent
\textbf{Efficiency Analysis.}
Table~\ref{tab:efficiency_module} summarizes the average per-query computational cost of each component. GVRF introduces negligible overhead (+0.16M parameters and +0.04 ms) while improving the mean mAP by 4.77\%. GND and CMQR are \textit{training-free} modules with no additional learnable parameters. GND increases the per-query latency from 0.26 ms to 4.05 ms, while CMQR adds 3.22 ms. Together, they improve the mean mAP by 16.74\% with only 7.27 ms of additional inference time, achieving a competitive balance between retrieval accuracy and efficiency.

\begin{table}[ht]
\centering
\renewcommand{\arraystretch}{1.08}
\setlength{\tabcolsep}{2.8pt}
\small
\begin{tabular}{ccc cccc}
\toprule
\textbf{GVRF} & \textbf{GND} & \textbf{CMQR} & \textbf{Mean} & \textbf{Params} & \textbf{Train Mem} & \textbf{Latency} \\
\midrule
$\times$ & $\times$ & $\times$ & 39.80 & 0.40M & 0.02 GB & 0.22 ms \\
$\checkmark$ & $\times$ & $\times$ & 44.57 & 0.56M & 0.03 GB & 0.26 ms \\
$\checkmark$ & $\checkmark$ & $\times$ & 54.65 & 0.56M & 0.03 GB & 4.05 ms \\
$\checkmark$ & $\checkmark$ & $\checkmark$ & 61.31 & 0.56M & 0.03 GB & 7.27 ms \\
\bottomrule
\end{tabular}
\caption{
Component-wise efficiency analysis.
}
\label{tab:efficiency_module}
\end{table}

\begin{figure}[ht]
\centering
\includegraphics[width=\linewidth]{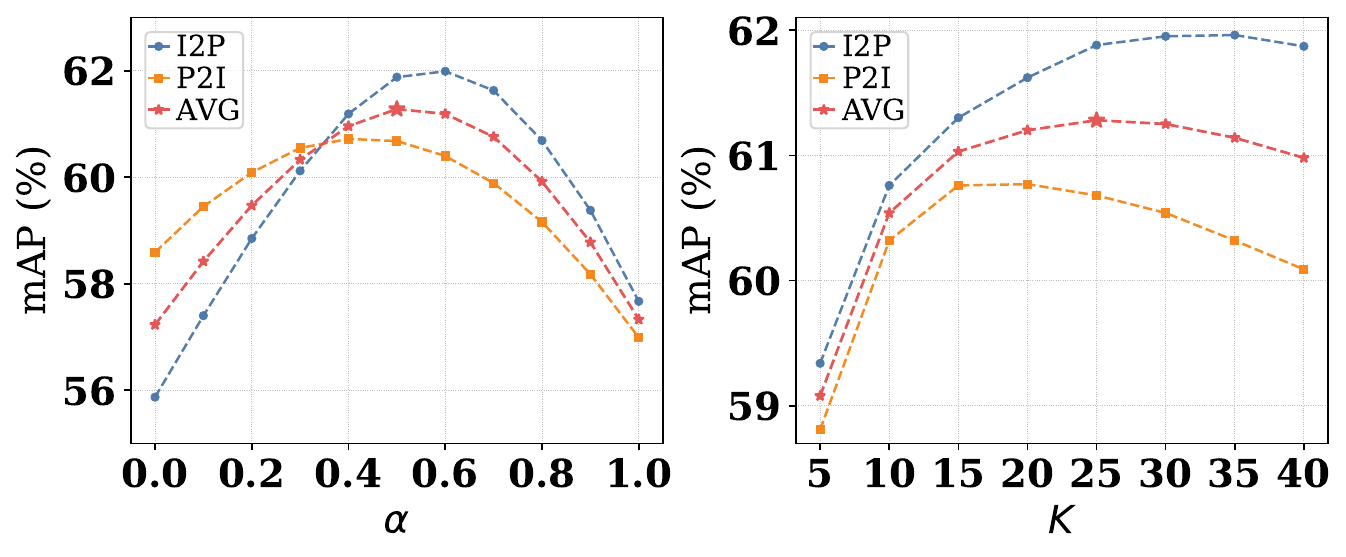}
\caption{
Sensitivity analysis of TeDiff with respect to the fusion weight $\alpha$, and diffusion neighborhood size $K$.
}
\label{fig:sensitivity}
\end{figure}

\noindent
\textbf{Sensitivity Analysis.}
Figure~\ref{fig:sensitivity} illustrates the sensitivity of TeDiff to the fusion weight $\alpha$ and the diffusion neighborhood size $K$. As $\alpha$ increases, the retrieval performance first improves and then declines, achieving the best average performance at $\alpha=0.5$. This result suggests that geometric and visual representations capture different discriminative information, and a balanced fusion leads to the most effective 3D representation. For $K$, the performance consistently improves as the neighborhood size increases from 5 to 25, but slightly declines with larger neighborhoods due to the introduction of noisy neighbors. Based on these observations, we set $\alpha=0.5$ and $K=25$ as the default hyperparameters.

\section{Conclusion}
In this paper, we studied open-set 2D-3D cross-modal retrieval, a practical yet unexplored setting. We proposed TeDiff to address the modality gap and semantic shifts. 
TeDiff fuses point cloud geometric representations with visual features to improve cross-modal alignment. It further diffuses gallery features over similarity-aware neighborhoods and refines query representations using relevant cross-modal neighbors to mitigate semantic shifts. Extensive experiments on our curated benchmarks demonstrated consistent improvements over existing methods in both 2D-to-3D and 3D-to-2D retrieval. 
Future work will explore more adaptive test-time strategies for larger-scale real-world scenarios.

\section*{Acknowledgments}
This work was supported in part by National Natural Science Foundation of China under
Grant Nos. 62276111, 62302188, 61806027, 62076041 and 62172458, and in part by the Fundamental Research Funds for the Central Universities under Project 2662023XXPY002, 2662023LXPY005, and SZYJY2023010.

\bibliography{aaai2027}

% Supplementary material follows the shared References section.
\newpage
\appendix
\setcounter{secnumdepth}{1}
\section*{Supplementary Material}

%%%%%%%%%%%%%%%%%%%%%%%%%%%%%%%%%%%%%%%%%%%%%%%%%%%%%%%%%%%%%%%
This supplementary material provides additional analyses, implementation details, and experimental results. Section~\ref{structure} analyzes local structures in the unseen gallery and shows that Gallery Neighborhood Diffusion (GND) improves neighborhood consistency. Section~\ref{Details} describes the implementation details and experimental settings, while Section~\ref{results} reports additional experimental evaluations.
\section{Analysis of Unseen Gallery Structure}
\label{structure}
\begin{figure*}[!t]
\centering
\includegraphics[width=\linewidth,height=0.42\textheight,keepaspectratio]{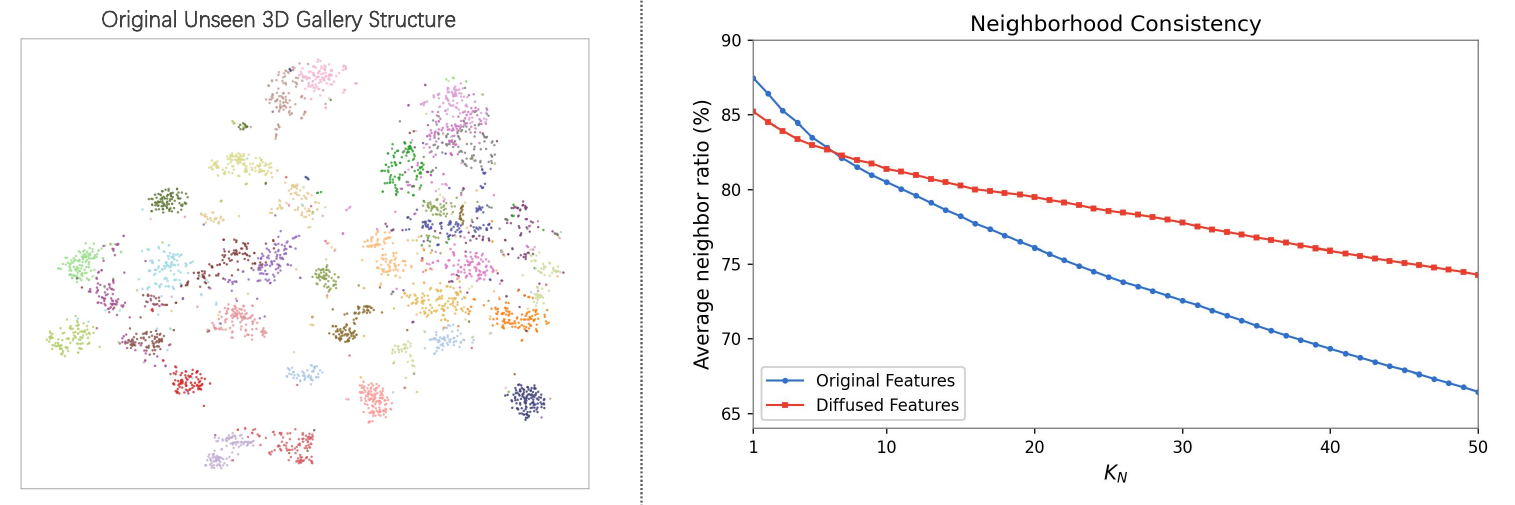}
\caption{
Analysis of the unseen 3D gallery structure on OS-MN40-CMR. \textit{Left:} t-SNE visualization of the original features, where colors denote the 32 unseen categories. Despite global overlap, same-category samples retain clear local aggregation. \textit{Right:} neighborhood consistency computed using Eq.~\eqref{eq:neighbor_consistency}. The original features show slightly higher consistency when only the closest few neighbors are considered, reflecting reliable immediate-neighbor relationships. As the evaluation
neighborhood expands, the consistency of the original features decreases more rapidly, whereas that of the diffused features declines more slowly and remains higher. This comparison indicates improved structural coherence over broader neighborhoods after diffusion.
}
\label{fig:unseen_structure}
\end{figure*}

\noindent
To examine whether unseen gallery features retain local structures that can support feature diffusion, we take 2D-to-3D retrieval under the ViT-B backbone setting as an example and visualize the original 3D gallery embeddings using t-SNE~\cite{van2008visualizing}. As shown in the left panel of Figure~\ref{fig:unseen_structure}, although different unseen categories partially overlap globally, samples from the same category still exhibit clear local aggregation. The right panel reports neighborhood consistency computed directly in the embedding space. For each gallery sample, we calculate the ratio of same-category samples among its $K_N$ nearest neighbors. The reported consistency is obtained by averaging this ratio over all gallery samples:
\begin{equation}
R(K_N)
=
\frac{1}{N_g K_N}
\sum_{r=1}^{N_g}
\sum_{v\in\mathcal{N}_{K_N}(r)}
\mathbb{I}(y_v=y_r)
\times 100\%,
\label{eq:neighbor_consistency}
\end{equation}
where $\mathcal{N}_{K_N}(r)$ contains the indices of the $K_N$ nearest non-self neighbors of gallery sample $r$, $y_r$ and $y_v$ denote the category labels of samples $r$ and $v$, respectively, and $\mathbb{I}(\cdot)$ is the indicator function, which equals one if $y_v=y_r$ and zero otherwise.

Before diffusion, the original features achieve over 80\% consistency in small neighborhoods, confirming the presence of informative local structures. At very small $K_N$, the original features show slightly higher consistency because their immediate neighbors are already highly reliable, whereas diffusion aggregates information over a broader neighborhood and may mildly smooth these fine-grained relationships. However, practical retrieval scenarios typically involve large galleries with numerous candidate instances, making consistency over broader neighborhoods particularly important. As $K_N$ increases, the diffused features exhibit a slower decline and maintain higher consistency.

\renewcommand{\algorithmicrequire}{\textbf{Input:}}
\renewcommand{\algorithmicensure}{\textbf{Output:}}
\begin{algorithm}[t]
\caption{Inference Procedure of TeDiff}
\label{alg:test_time_tediff}
\begin{algorithmic}[1]
\REQUIRE
$\{\mathbf{z}_a^I\}_{a=1}^{N_q}$,
$\{\mathbf{z}_b^P,\mathbf{z}_b^D\}_{b=1}^{N_g}$;
$\alpha, K,K_q,\tau_d,T$
\ENSURE
Query-gallery similarity matrix:
$\mathbf{S}^{qg}\in\mathbb{R}^{N_q\times N_g}$
\STATE Fuse 3D representations:
$\mathbf{z}_b^F = \alpha\mathbf{z}_b^P+(1-\alpha)\mathbf{z}_b^D$.
\STATE Set image query features $\{\mathbf{q}_a\}_{a=1}^{N_q} = \{\mathbf{z}_a^I\}_{a=1}^{N_q}$ and construct gallery matrix
$\mathbf{G}=[\mathbf{z}_1^F,\mathbf{z}_2^F,\ldots,\mathbf{z}_{N_{\mathrm{g}}}^F]^\top \in \mathbb{R}^{N_{\mathrm{g}}\times d}$.
\STATE Build a similarity-aware affinity matrix $\mathbf{A}$ with $K$ nearest neighbors and diffusion temperature $\tau_d$.
\STATE Initialize $\mathbf{H}^{(0)}=\mathbf{G}$.
\FOR{$t=0$ to $T-1$}
    \STATE $\mathbf{H}^{(t+1)} = \operatorname{Norm}\left(\mathbf{A}\mathbf{H}^{(t)}\right)$.
\ENDFOR
\STATE Set $\widetilde{\mathbf{G}}=\mathbf{H}^{(T)} = [\widetilde{\mathbf{z}}_1^F, \widetilde{\mathbf{z}}_2^F, \ldots, \widetilde{\mathbf{z}}_{N_g}^F]^\top$.
\FOR{$a=1$ to $N_q$}
    \STATE Select the top-$K_q$ cross-modal neighbors
    $\mathcal{N}_{K_q}(a)$ for query $\mathbf{q}_a$ from the diffused gallery $\widetilde{\mathbf{G}}$.
    \STATE Compute refined query representation:
    $\mathbf{q}_a^{\mathrm{ref}} = \operatorname{Norm}\left( \frac{1}{K_q} \sum_{c\in\mathcal{N}_{q}(a)} \widetilde{\mathbf{z}}_c^F \right)$.
    \FOR{$b=1$ to $N_g$}
        \STATE Compute similarity $S_{ab}^{qg} = (\mathbf{q}_a^{\mathrm{ref}})^\top \widetilde{\mathbf{z}}_b^F$.
    \ENDFOR
\ENDFOR
\STATE Form the similarity matrix
$\mathbf{S}^{qg}
\in\mathbb{R}^{N_q\times N_g}$.
\RETURN $\mathbf{S}^{qg}$
\end{algorithmic}
\end{algorithm}

\section{Additional Implementation Details}
\label{Details}

\subsection{Pseudo-Code for TeDiff Inference}
\noindent
Algorithm~\ref{alg:test_time_tediff} presents the complete inference pipeline of TeDiff. Here, $\{\mathbf{z}_a^I\}_{a=1}^{N_q}$ denotes the image features, while $\{\mathbf{z}_b^P\}_{b=1}^{N_g}$ and
$\{\mathbf{z}_b^D\}_{b=1}^{N_g}$ denote the point-cloud geometric and projected-view features of the 3D objects, respectively. Moreover, $\alpha$ is the fusion weight, $K$ and $K_q$ are the neighborhood sizes used for gallery diffusion and query refinement, $\tau_d$ is the diffusion
temperature, and $T$ is the number of diffusion steps. The output is the query-gallery similarity matrix
$\mathbf{S}^{qg}\in\mathbb{R}^{N_q\times N_g}$, which is used to rank gallery candidates for each query.

\begin{table*}[t]
\centering
\renewcommand{\arraystretch}{1.4}
\begin{tabular}{l|p{5.0cm}|p{8.5cm}}
\toprule
\textbf{Dataset} & \textbf{Seen Categories (Training)} & \textbf{Unseen Categories (Testing)} \\
\midrule

\textbf{OS-MN10-CMR}
&
chair, table
&
bathtub, bed, desk, dresser, monitor, night\_stand, sofa, toilet
\\
\midrule

\textbf{OS-MN40-CMR}
&
table, night\_stand, glass\_box, flower\_pot,
keyboard, monitor, airplane, sink
&
bottle, mantel, cup, tv\_stand, desk, sofa,
bed, car, stool, bowl, bookshelf,
curtain, toilet, chair, bathtub,
wardrobe, guitar, dresser, vase,
stairs, cone, door, person,
radio, piano, laptop, plant,
bench, lamp, xbox, range\_hood, tent
\\
\midrule

\textbf{OS-ABO21-CMR}
&
table, tent, plant or flower pot, mirror
&
chair, exercise weight, cart,
shelf, cabinet, lamp, bed,
container or basket, dresser,
picture frame or painting,
ottoman, fan, bench, vase,
pillow, ladder, sofa
\\
\bottomrule
\end{tabular}
\caption{Category partitions under the open-set setting.}
\label{tab:category_split}
\end{table*}

\begin{table*}[t]
\centering
\renewcommand{\arraystretch}{1.08}
\begin{tabular}{ccccccccccc}
\toprule
\multirow{2}{*}{Backbone} &
\multirow{2}{*}{Method} &
\multicolumn{3}{c}{OS-MN10-CMR} &
\multicolumn{3}{c}{OS-MN40-CMR} &
\multicolumn{3}{c}{OS-ABO21-CMR} \\
\cmidrule(lr){3-5}
\cmidrule(lr){6-8}
\cmidrule(lr){9-11}

&
&
I2P & P2I & Mean &
I2P & P2I & Mean &
I2P & P2I & Mean \\
\midrule

\multirow{3}{*}{ViT-B}
& \textit{w/o }
& 73.82 & 72.61 & 73.21
& 61.28 & 59.52 & 60.40
& 62.75 & 62.36 & 62.56 \\

& \textit{w/ }
& \textbf{74.46} & \textbf{73.50} & \textbf{73.98}
& \textbf{61.88} & \textbf{60.74} & \textbf{61.31}
& \textbf{62.94} & \textbf{63.27} & \textbf{63.10} \\

& \cellcolor{gray!15}\textit{Improve}
& \cellcolor{gray!15}+0.64
& \cellcolor{gray!15}+0.89
& \cellcolor{gray!15}+0.77
& \cellcolor{gray!15}+0.60
& \cellcolor{gray!15}+1.22
& \cellcolor{gray!15}+0.91
& \cellcolor{gray!15}+0.19
& \cellcolor{gray!15}+0.91
& \cellcolor{gray!15}+0.54 \\

\addlinespace[4pt]
\cmidrule(lr){0-10}
\multirow{3}{*}{ViT-G}
& \textit{w/o }
& 75.24 & 73.80 & 74.52
& 62.74 & 63.12 & 62.93
& 68.96 & 65.99 & 67.47 \\

& \textit{w/ }
& \textbf{76.80} & \textbf{76.07} & \textbf{76.43}
& \textbf{63.57} & \textbf{64.38} & \textbf{63.98}
& \textbf{69.29} & \textbf{67.22} & \textbf{68.26} \\

& \cellcolor{gray!15}\textit{Improve}
& \cellcolor{gray!15}+1.56
& \cellcolor{gray!15}+2.27
& \cellcolor{gray!15}+1.91
& \cellcolor{gray!15}+0.83
& \cellcolor{gray!15}+1.26
& \cellcolor{gray!15}+1.05
& \cellcolor{gray!15}+0.33
& \cellcolor{gray!15}+1.23
& \cellcolor{gray!15}+0.79 \\
\bottomrule
\end{tabular}
\caption{
Effectiveness of the View Score Net. Retrieval performance (mAP, \%) on OS-MN10-CMR, OS-MN40-CMR, and OS-ABO21-CMR.
\textit{w/} denotes the proposed View Score Net, while \textit{w/o} directly averages the two view features.
The \textit{Improve} rows report the absolute gains over \textit{w/o }.
}
\label{tab:view_scorer_ablation}
\end{table*}
\subsection{Experimental Setup}

\textbf{Dataset Description.}
We curate three open-set 2D-3D cross-modal retrieval benchmarks from ModelNet10~\cite{wu20153d}, ModelNet40~\cite{wu20153d}, and ABO~\cite{collins2022abo}, as detailed below.

\noindent
\textbf{OS-MN10-CMR} is curated from ModelNet10~\cite{wu20153d}, a widely used
2D-3D cross-modal retrieval dataset comprising 10 indoor object categories. Since no established open-set partition is available for ModelNet10, we select 2 categories as seen and the remaining 8 as unseen to maintain a seen-to-unseen proportion similar to those of the other benchmarks. The resulting benchmark contains
1,481 training and 3,418 test instances.

\noindent
\textbf{OS-MN40-CMR} is curated from ModelNet40~\cite{wu20153d}, which contains
40 object categories with greater semantic and intra-class variations. We adopt the 8-seen/32-unseen category partition defined by HGM$^2$R~\cite{feng2023hypergraph}, resulting in 2,821 training and 9,487 test instances.
\noindent
\textbf{OS-ABO21-CMR} is curated from ABO~\cite{collins2022abo}, a real-world object
dataset with diverse geometric and appearance variations. Following HGM$^2$R~\cite{feng2023hypergraph}, we use the same 21 categories selected for open-set 3D object retrieval and adopt its partition of 4 seen and 17
unseen categories. The resulting benchmark contains 1,082 training and 5,557 test instances.

\begin{figure*}[!t]
\centering
\includegraphics[width=0.75\linewidth,height=0.32\textheight,keepaspectratio]{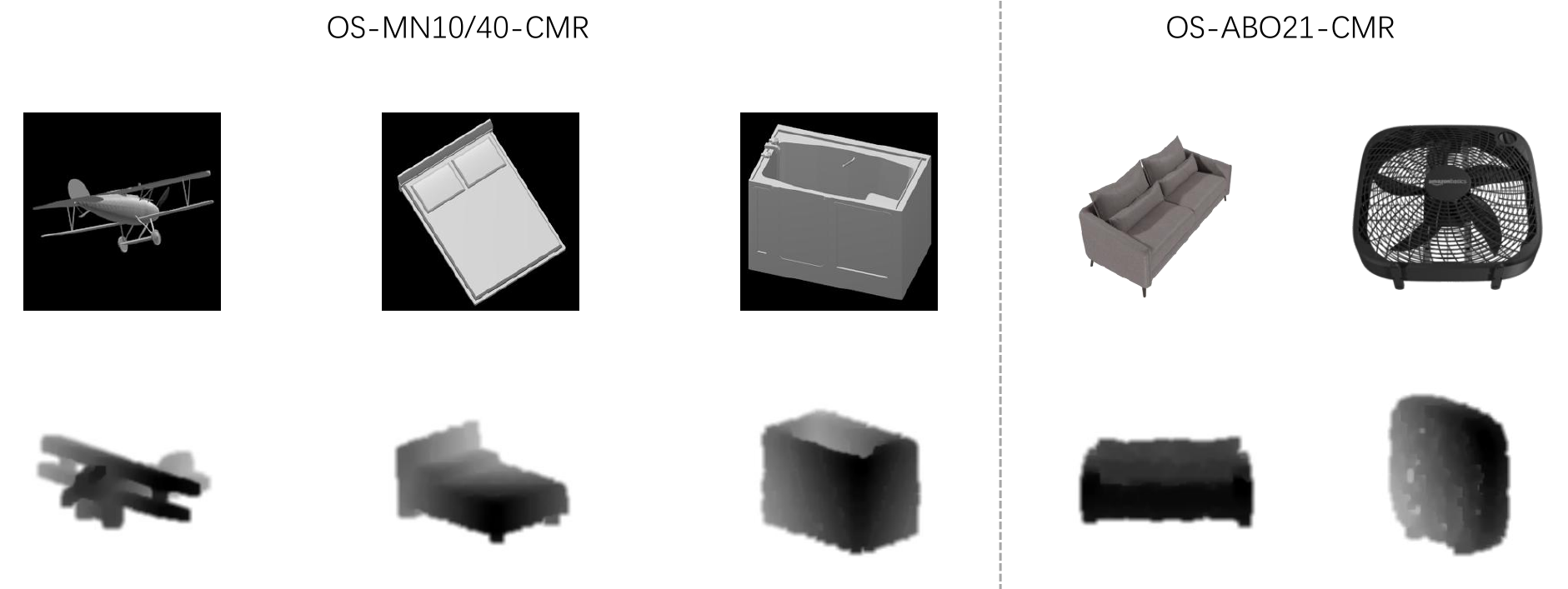}
\caption{
Representative examples of the constructed open-set 2D--3D retrieval benchmarks. OS-MN10/40-CMR contains synthetic CAD objects, whereas OS-ABO21-CMR contains real-world product objects with richer appearance variations. For each object, we show the rendered image and its corresponding depth map.
}
\label{fig:dataset_examples}
\end{figure*}

For all benchmarks, training instances are drawn exclusively from seen categories, while retrieval is evaluated only on unseen categories. Representative examples of the constructed open-set 2D-3D retrieval benchmarks are shown in Figure~\ref{fig:dataset_examples}. The exact category partitions are listed in Table~\ref{tab:category_split}.

\noindent
\textbf{Additional Implementation Details.}
We adopt the evaluation protocol commonly used in existing 2D-3D cross-modal retrieval methods~\cite{feng2023rono,gan2024dac,zhang2024hope,Yang2025Noise-Robust} and report mean average precision (mAP) for both Image-to-Point (I2P) and Point-to-Image (P2I) retrieval.
For a fair comparison, all methods use two image views per object during both training and evaluation.
Following PointCLIP~\cite{zhu2023pointclip}, we generate $N$=10 projected depth views for each 3D object and encode them using the same frozen visual encoder to obtain projected-view features.
The loss-balancing coefficient $\lambda$ is set to 1.5 for OS-MN10-CMR and OS-MN40-CMR, and to 0.05 for OS-ABO21-CMR.

\noindent
\textbf{Comparison Methods.}
Since no existing method is specifically designed for open-set 2D-3D cross-modal retrieval, direct comparison remains challenging. Existing open-set retrieval methods primarily perform within-modality object retrieval and are not directly applicable to bidirectional 2D-3D cross-modal retrieval. We therefore adapt representative cross-modal retrieval baselines to our open-set evaluation setting.

For the text-image methods in Group I, including
AGAH~\cite{gu2019adversary}, DSCMR~\cite{zhen2019deep},
DAGNN~\cite{qian2021dual}, UCCH~\cite{hu2022unsupervised},
DNpH~\cite{qin2024deep}, NRCH~\cite{wang2024robust}, and
RSCL~\cite{qin2026robust}, we replace the original text inputs with 3D features extracted by the same pretrained 3D backbone while retaining their core architectures and learning objectives. For the 2D-3D methods in Group II, CLF~\cite{jing2021cross} is trained directly on paired samples from seen categories. For HOPE~\cite{zhang2024hope}, RONO~\cite{feng2023rono}, DAC~\cite{gan2024dac}, and NRCL~\cite{Yang2025Noise-Robust}, components that require semi-supervised or noisy-label assumptions unavailable in our setting are disabled, while their core cross-modal retrieval frameworks are retained. All baselines are trained exclusively on seen categories and evaluated using the same unseen-category splits. They use identical pretrained image and 3D backbones and follow the same I2P/P2I retrieval protocol.

\section{Additional Experimental Results}
\label{results}

\subsection{Effect of View Score Net}
\begin{figure}[!htb]
\centering
\includegraphics[width=\linewidth,height=0.32\textheight,keepaspectratio]{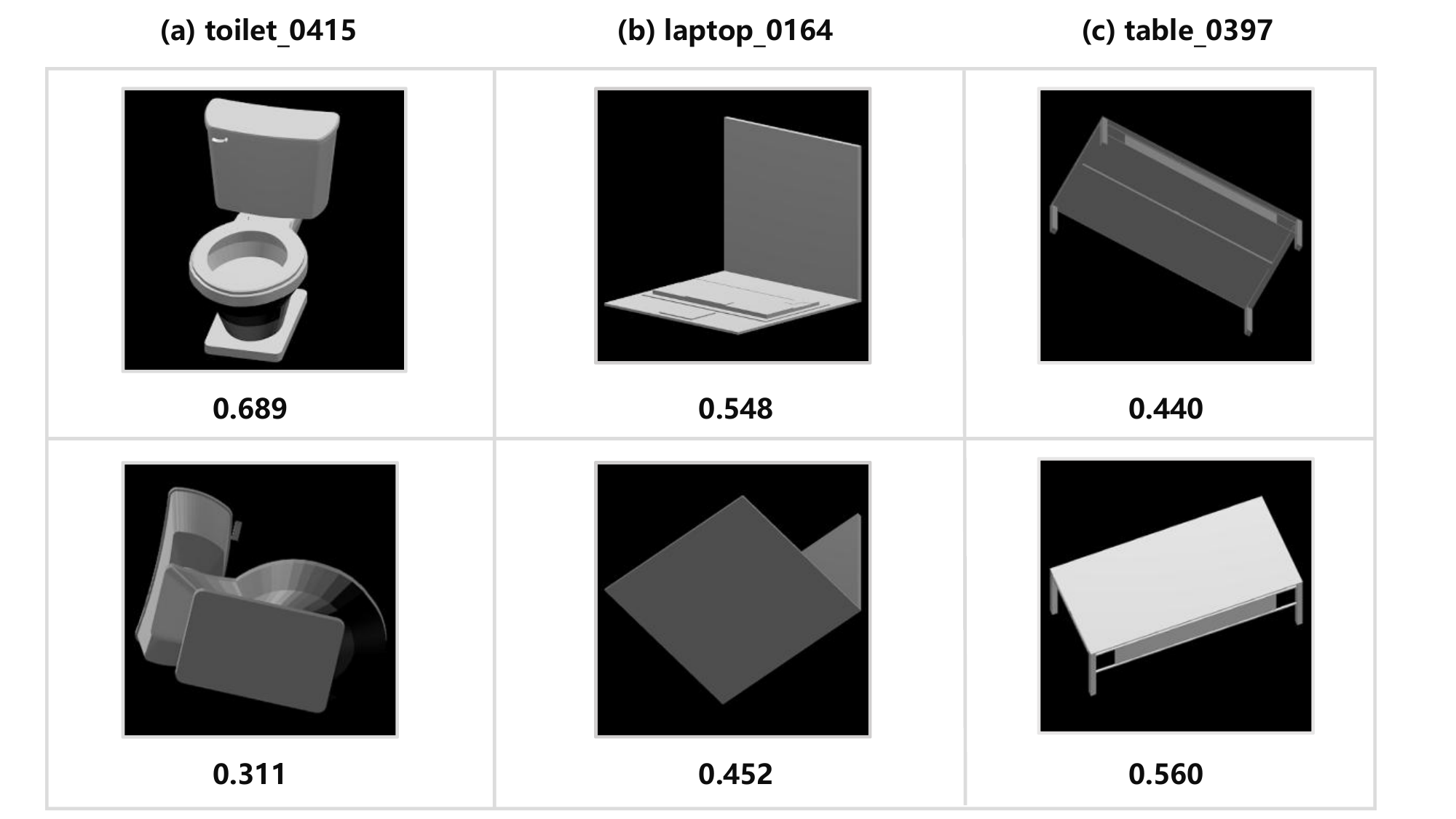}
\caption{Visualization of the view weights learned by the View Score Net. Each column shows the two image views of an object, with their learned weights reported below.}
\label{fig:view_score}
\end{figure}

\noindent
To better exploit the complementary information across multiple image views, we introduce a lightweight View Score Net that adaptively estimates their importance and aggregates the corresponding features. Figure~\ref{fig:view_score} visualizes the learned view weights for three randomly selected objects. The network generally assigns larger weights to views that reveal more distinctive object structures and lower weights to
less informative views. This adaptive weighting emphasizes discriminative visual cues and facilitates cross-modal matching. Table~\ref{tab:view_scorer_ablation}
further compares the View Score Net with average pooling, where the two view features contribute equally. The View Score Net consistently improves retrieval performance across all datasets and backbone settings. With ViT-B,
it yields absolute mean mAP gains of \textbf{0.77\%}, \textbf{0.91\%}, and \textbf{0.54\%} on OS-MN10-CMR, OS-MN40-CMR, and OS-ABO21-CMR, respectively. Consistent improvements are
also observed when using the ViT-G backbone.

\subsection{Effect of Similarity-Aware Affinity Graph}
\noindent
To suppress noisy or semantically irrelevant neighbors under semantic shifts, GND constructs a similarity-aware affinity graph that adaptively weights neighborhood contributions according to feature similarity. Table~\ref{tab:affinity} compares this design with uniform
weighting, where all selected neighbors contribute equally during diffusion. Similarity-aware weighting consistently improves the mean mAP across all three datasets, with an average gain of \textbf{0.88\%} . These results demonstrate that assigning larger weights to more similar neighbors reduces the influence of unreliable neighborhood connections, resulting in more
robust feature diffusion at test time.

\begin{table}[h]
\centering
\renewcommand{\arraystretch}{1.0}
\begin{tabular}{lccc}
\toprule
Dataset & Uniform & Sim-Aware & Gain \\
\midrule
OS-MN10-CMR  & 73.39 & \textbf{73.98} & +0.59 \\
OS-MN40-CMR  & 60.34 & \textbf{61.31} & +0.97 \\
OS-ABO21-CMR & 62.03 & \textbf{63.10} & +1.07 \\
\midrule
Average & 65.25 & \textbf{66.13} & \textbf{+0.88} \\
\bottomrule
\end{tabular}
\caption{Effect of similarity-aware affinity weighting using the ViT-B backbone. Values denote the mean mAP (\%) over I2P and P2I retrieval.}
\label{tab:affinity}
\end{table}
\noindent
\subsection{Effect of Diffusion Steps}
We evaluate the effect of the number of diffusion iterations $T$ in GND. As shown in Table~\ref{tab:sensitivity_steps}, the mean retrieval performance improves as $T$ increases from 1 to 5 and reaches its maximum at $T=5$. Further increasing $T$ slightly degrades the performance. This suggests that
a moderate number of diffusion iterations provides sufficient neighborhood propagation, whereas excessive diffusion may over-smooth feature representations and weaken discriminative local structures.
\begin{table}[!h]
\centering
\renewcommand{\arraystretch}{1.0}
\begin{tabular}{@{\hspace{6pt}}c@{\hspace{16pt}}c@{\hspace{16pt}}c@{\hspace{16pt}}c@{\hspace{16pt}}}
\toprule

$T$ & I2P$ $ & P2I$ $ & Mean$\uparrow$ \\
\midrule
1 & 59.41 & 58.21 & 58.81 \\
3 & 61.34 & 60.50 & 60.92 \\
5 & 61.88 & 60.74 & \textbf{61.31} \\
7 & 62.05 & 60.49 & 61.27 \\
9  & 62.04 & 60.15 & 61.10 \\
\bottomrule
\end{tabular}
\caption{Effect of the number of diffusion iterations $T$ in GND on OS-MN40-CMR using the ViT-B backbone. Results are reported as mAP (\%).}
\label{tab:sensitivity_steps}
\end{table}

\end{document}